\documentclass{article}
\usepackage{iclr2027_conference,times}

\usepackage{amsmath,amsfonts,bm}

\def\eqref#1{equation~\ref{#1}}

\def\1{\bm{1}}

\DeclareMathAlphabet{\mathsfit}{\encodingdefault}{\sfdefault}{m}{sl}
\SetMathAlphabet{\mathsfit}{bold}{\encodingdefault}{\sfdefault}{bx}{n}

\newcommand{\E}{\mathbb{E}}

\newcommand{\KL}{D_{\mathrm{KL}}}

\usepackage{amsmath,amssymb,amsthm,mathtools}
\usepackage{booktabs,array,algorithm,algpseudocode}
\usepackage{graphicx,xcolor,needspace}
\usepackage{hyperref}
\hypersetup{
  colorlinks=true,
  linkcolor=red,
  citecolor=blue,
  urlcolor=blue,
  pdftitle={Rethinking Tokenization for Discrete Diffusion Language Models},
  pdfauthor={Sanghyun Lee, Jaeho Lee, Jiho Park, Wonjin Nam, Seungho Jang, Jaewoon Lee, Seungryong Kim}
}
\usepackage{url}
\newtheorem{theorem}{Theorem}
\newtheorem{proposition}[theorem]{Proposition}
\newtheorem{corollary}[theorem]{Corollary}

\theoremstyle{remark}

\DeclareMathOperator{\Ent}{H}
\DeclareMathOperator{\TC}{TC}
\newcommand{\Prob}{\mathbb P}
\newcommand{\ind}{\mathbf 1}
\title{Rethinking Tokenization for Discrete\\ Diffusion Language Models}

\author{\bfseries Sanghyun Lee\textsuperscript{1}, Jaeho Lee\textsuperscript{1},
Jiho Park\textsuperscript{1}, Wonjin Nam\textsuperscript{1} \\
\bfseries Seungho Jang\textsuperscript{1}, Jaewoon Lee\textsuperscript{2},
Seungryong Kim\textsuperscript{1,\textdagger} \\[4pt]
\normalfont\textsuperscript{1} Korea Advanced Institute of Science \& Technology (KAIST), Republic of Korea \\
\normalfont\textsuperscript{2} Seoul National University (SNU), Republic of Korea \\[2pt]
\normalfont\textsuperscript{\textdagger} Corresponding author.
}
\iclrfinalcopy

\begin{document}

\maketitle
\lhead{Preprint}

\begin{abstract}
Discrete diffusion models offer a potential speed advantage over autoregressive models by generating multiple tokens per denoising step. However, parallel decoding samples each position independently within a denoising step. This ignores the dependence between tokens generated in the same step.
This discrepancy, known as factorization error, can grow as more tokens are decoded in parallel. Prior work has sought to reduce this error through sampling schedules or auxiliary models, but these approaches modify how tokens are grouped or how their joint dependencies are modeled without changing the tokens themselves.
Discrete diffusion models commonly inherit tokenizers designed for autoregressive models, without explicitly considering the dependencies exposed by independent parallel decoding. Since token boundaries determine which dependencies remain across independently predicted positions, we investigate how inherited tokenizer designs shape factorization error in discrete diffusion models.
Lossless tokenizers sharing vocabulary size and per-example encoded lengths achieve the same oracle denoising loss, yet they can incur different factorization errors under parallel sampling. We decompose this error exactly by interaction order, separating schedule-determined weights from tokenizer-determined interactions. This decomposition clarifies when pairwise dependence suffices for comparing tokenizers and when higher-order interactions alter the ranking.
We compare BPE, WordPiece, Unigram, and a weighted pointwise mutual information (WPMI) merge criterion motivated by the adjacent pairwise component in this decomposition. Experiments on LM1B and OpenWebText show that tokenizers with similar compression and prediction loss can diverge in generation quality as the number of denoising steps decreases.
Our findings suggest that tokenizer selection, commonly inherited from autoregressive language-modeling pipelines, may need to be rethought for discrete diffusion language models.
\end{abstract}

\section{Introduction}

Discrete diffusion models have emerged as a promising paradigm for accelerating text generation through parallel token prediction.
Unlike autoregressive models that generate one token at a time, they predict multiple tokens in parallel within each denoising step and can thereby reduce the number of sequential decoding steps and lower generation latency.
Recent work has extended this approach to large-scale language models~\citep{team2026diffusiongemma,song2025seed,labs2025mercury}.

However, parallel decoding exposes a gap between training and generation because learning accurate token-wise conditionals does not guarantee a correct joint distribution under independent sampling. Given observed tokens $Z_C$ and update positions $B$, factorized decoding approximates the joint conditional as $p(Z_B\mid Z_C)\approx\prod_{i\in B}p_\theta(Z_i\mid Z_C)$. Each token is sampled from the same context without conditioning on the other outputs generated in that step. Any remaining dependence among these outputs is therefore discarded, introducing factorization error even when the individual marginals are exact. Prior work has addressed this factorization error by introducing additional models~\citep{liu2025discrete, xu2025energy} for joint dependence or by selecting denoising schedules~\citep{park2025jump} that reduce the dependencies exposed at each step.

These approaches adjust the dependencies exposed during sampling but do not change the tokens themselves. However, tokenization reshapes the dependency structure among tokens by determining which dependencies are absorbed within a single token and which remain between tokens sampled independently. Changing tokenization can therefore change the factorization error even under the same model architecture and sampling procedure. Despite this influence, discrete diffusion language models commonly retain tokenizers developed for autoregressive language modeling. These tokenizers were designed to optimize corpus statistics and compression efficiency.
This mismatch between inherited tokenizer design and independent parallel decoding motivates us to examine tokenization as a separate design variable.
\begin{figure}[t]
    \centering
    \includegraphics[width=\textwidth]{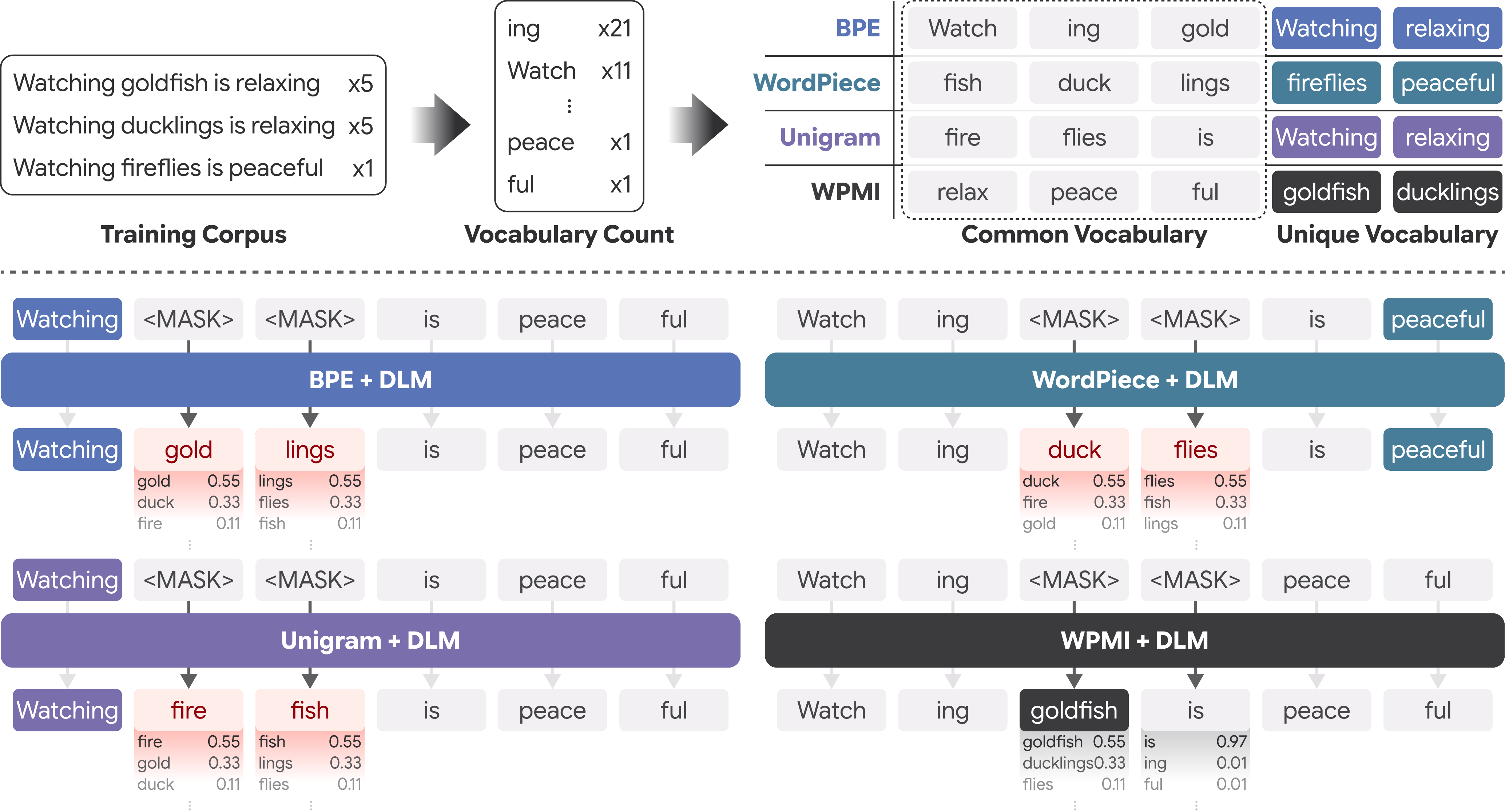}
    \caption{\textbf{Tokenization shapes parallel factorization error.} Schematic illustration with hypothetical prediction probabilities, not measured or oracle conditionals of the depicted corpus.
\textbf{Top:} Starting from the same corpus and initial pieces, BPE, WordPiece, Unigram, and WPMI construct different vocabularies under the same budget.
\textbf{Bottom:} These token boundaries determine which dependencies are modeled within a token versus across independently sampled positions. Fragmented units can produce combinations not seen in this illustrative corpus (e.g., \texttt{gold}+\texttt{lings}, \texttt{fire}+\texttt{fish}), while merging a word into a single token avoids this cross-token factorization.}
    \label{fig:placeholder}
\end{figure}

In this work, we investigate how tokenizer design shapes factorization error in masked diffusion language models.
Our contributions are as follows:
\begin{itemize}
    \item \textbf{Tokenization-dependent factorization error.}
    We show that lossless tokenizers with matched vocabulary size
 and per-example encoded lengths share the oracle denoising optimum but can incur different parallel sampling errors.  Under fixed-size unmasking, we derive an exact decomposition that separates sampling weights from tokenizer-induced interactions.

    \item \textbf{Implications for tokenizer design.}
    We characterize when pairwise comparisons remain informative despite higher-order interactions and quantify their sensitivity to differences in conditional dependence. Restricting the pairwise term to adjacent pairs actionable by a single merge and decomposing by pair type naturally yields weighted pointwise mutual information (WPMI) as the corresponding merge criterion. While WPMI itself has been used in other contexts such as phrase discovery~\citep{hazen2012modeling}, we motivate it here as a lexical criterion through the analysis of parallel factorization error and study its behavior in masked diffusion language models.

    \item \textbf{Exploration of the tokenization design space.}
    We compare BPE~\citep{sennrich2016neural}, WordPiece~\citep{schuster2012japanese}, Unigram~\citep{kudo2018subword}, and a WPMI merge criterion motivated by the adjacent pairwise term, on LM1B~\citep{chelba2013one} and OpenWebText~\citep{Gokaslan2019OpenWeb}. We verify that these tokenizers achieve similar compression and held-out prediction quality, and examine whether they remain equally robust as the number of denoising steps decreases.
\end{itemize}
Together, these analyses establish that parallel factorization error depends not only on how tokens are generated but also on how they are defined.

\section{Preliminaries}
\label{sec:preliminaries}

\subsection{Tokenization}
\label{sec:tokenization}

\paragraph{Notation.}
A tokenizer represents a raw string as a sequence of discrete tokens.
Let $X\sim p_X$ have finite support in $\Sigma^\ast$ for a finite
raw alphabet $\Sigma$. A deterministic tokenizer
$\tau=(V_\tau,E_\tau,D_\tau)$ consists of a finite vocabulary
$V_\tau$, an encoder $E_\tau:\Sigma^\ast\to V_\tau^\ast$ and
a decoder $D_\tau:V_\tau^\ast\to\Sigma^\ast$.
Its output is $Z^\tau=E_\tau(X)$ with encoded length
$N_\tau=|Z^\tau|$. We assume
$D_\tau(E_\tau(x))=x$ on the source support. Write $p_\tau^Z$ and $p_\tau^N$ for the token-sequence and length
laws, and $p_{\tau,n}$ for the token law conditional on
$N_\tau=n$. The operators $\Ent_{\tau,n}$ and $I_{\tau,n}$
use this conditional law. For a fixed tokenizer we write
$Z=Z^\tau$. Observed tokens retain their position indices.
All logarithms are natural unless stated otherwise.

\paragraph{Standard tokenizers.}
Let $c(u,v)$ and $c(u)$ denote adjacent-pair and single-token
counts in the current corpus. \textbf{BPE}~\citep{sennrich2016neural,gage1994new} constructs its vocabulary by repeatedly merging the pair with the largest $c(u,v)$. For \textbf{WordPiece}~\citep{schuster2012japanese}, we use the association-based merge score $c(u,v)/(c(u)c(v))$. \textbf{Unigram}~\citep{kudo2018subword} fits token probabilities $\vartheta(v)$ using likelihood summed over valid segmentations and prunes an overcomplete vocabulary according to the estimated likelihood loss. Encoding selects the segmentation maximizing $\prod_i\vartheta(z_i)$, with a fixed tie-breaking rule. The fitted probabilities $\vartheta$ define the segmentation model and are distinct from the induced data distribution $p_\tau^Z$.

\subsection{Masked Diffusion Models}
\label{sec:masked_diffusion}
Masked diffusion corrupts tokens to an absorbing mask state and learns to reverse this corruption~\citep{austin2021structured,sahoo2024simple,shi2024simplified}. At a supported length $n$, let $Z\sim p_{\tau,n}$, $[n]=\{1,\ldots,n\}$, and $\mathsf m\notin V_\tau$ be the mask symbol. The noisy state is $Z_t\in(V_\tau\cup\{\mathsf m\})^n$, with $\mathcal M_t=\{i:Z_{t,i}=\mathsf m\}$.

\paragraph{Forward masking.}
The forward process independently replaces tokens with an absorbing
mask $\mathsf m$. Once masked, a token remains masked.
Starting from $Z_0=Z$, the time-$t$ marginal factorizes as
$q_t(z_t\mid z)=\prod_{i=1}^{n}q_t(z_{t,i}\mid z_i)$, where
\begin{equation}
q_t(y\mid v)
=
\alpha_t\ind\{y=v\}
+
(1-\alpha_t)\ind\{y=\mathsf m\}.
\label{eq:forward_masking}
\end{equation}
The noise schedule $\alpha_t$ is absolutely continuous and
differentiable on $(0,1)$. It decreases strictly from
$\alpha_0=1$ to $\alpha_1=0$, yielding $Z_1=\mathsf m^n$.
Numerical cutoffs are distinguished from these full-noise endpoints.

\paragraph{Denoising objective.}
A denoiser $p_{\theta,i}(\cdot\mid Z_t,t)$ predicts the clean token
at each masked position. Training minimizes the continuous-time
negative evidence lower bound (NELBO) conditional on encoded
length~\citep{sahoo2024simple,shi2024simplified}:
\begin{equation}
\mathcal L_{\mathrm{MDM}}(\theta;\tau)
=
\int_0^1
\frac{-\dot\alpha_t}{1-\alpha_t}
\E_{Z,Z_t}\!\left[
-\sum_{i\in\mathcal M_t}
\log p_{\theta,i}(Z_i\mid Z_t,t)
\right]dt.
\label{eq:mdm_objective}
\end{equation}
Here $Z\sim p_\tau^Z$ and $Z_t\sim q_t(\cdot\mid Z)$.
The loss sums over masked positions and averages over source
sequences without per-token normalization. The length-$n$ setup
applies separately to each sequence in this expectation.

\paragraph{Parallel unmasking.}
Starting from $\mathsf m^n$, sampling follows an ordered partition
$\mathcal S=(B_1,\ldots,B_K)$ of $[n]$.
Round $k$ independently samples positions in $B_k$ given the
previously revealed tokens at $O_k=\bigcup_{\ell<k}B_\ell$.
We use a common $\Pi=(\Pi_n)$ across tokenizers, where
$\mathcal S\sim\Pi_n$ is independent of token values conditional
on length $n$.
With exact conditionals, the sampling law is
\begin{equation}
p_{\tau,\mathcal S}^{\parallel}(z\mid n)
=
\prod_{k=1}^{K}\prod_{i\in B_k}
p_{\tau,n}(z_i\mid z_{O_k}).
\label{eq:oracle_parallel_distribution}
\end{equation}
The learned sampler replaces these conditionals with denoiser
predictions on the corresponding masked input, with query times
determined by $n$ and $\mathcal S$
(Appendix~\ref{app:reverse-sampling}).

\paragraph{Factorization error.}
Independent parallel sampling can introduce factorization error by ignoring dependencies among co-generated tokens, even with exact marginals~\citep{liu2025discrete}. To isolate parallel factorization from prediction error, define
\begin{equation}
\mathcal E_\Pi(\tau\mid n)
:=
\E_{\mathcal S\sim\Pi_n}
\KL\!\left(
p_{\tau,n}
\,\middle\|\,
p_{\tau,\mathcal S}^{\parallel}(\cdot\mid n)
\right).
\label{eq:conditional_factorization_error}
\end{equation}
Its length average is
$\mathcal E_\Pi(\tau)
:=\E_{n\sim p_\tau^N}[\mathcal E_\Pi(\tau\mid n)]$.
The KL term measures the excess log loss of the schedule-induced sampling law relative to the true length-conditioned joint, yielding the dependence decomposition in Section~\ref{sec:tokenization_factorization}.

\section{Why Tokenizers Become Problematic in Discrete Diffusion}
\label{sec:tokenization_problem}
Tokenization does not change the total information a denoiser must recover: for any lossless tokenizer, the oracle denoising loss and the encoded-length entropy together equal the source entropy (Section~\ref{sec:oracle_mdm_loss}). However, when multiple tokens are sampled independently in a single round, the resulting factorization error depends on how the tokenizer distributes source dependence across token variables (Section~\ref{sec:tokenization_factorization}). This section separates these two effects to isolate the tokenizer-dependent component that persists even with an optimal denoiser.

\subsection{Oracle Training Loss under Tokenization}
\label{sec:oracle_mdm_loss}

We first establish that lossless tokenizers with matched encoded lengths share the same oracle denoising loss. This allows us to isolate tokenizer-dependent factorization error arising from independent parallel sampling. Under independent masking, the optimal denoiser at each masked position is the clean-data conditional given the visible tokens. Integrating these conditional entropies over the full noise interval shows that the oracle loss and encoded-length entropy together recover the same source entropy for every lossless tokenizer.

\begin{proposition}[Oracle denoising loss]
\label{prop:oracle_mdm_loss}
For the full-noise, sequence-summed objective
in~\eqref{eq:mdm_objective}, every deterministic lossless tokenizer
has $\mathcal L_{\mathrm{MDM}}^*(\tau):=\inf_\theta
\mathcal L_{\mathrm{MDM}}(\theta;\tau)$ satisfying
\begin{equation}
\mathcal L_{\mathrm{MDM}}^*(\tau)
=
\sum_n p_\tau^N(n)\Ent_{\tau,n}(Z)
=
\Ent(X)-\Ent(N_\tau),
\label{eq:oracle_mdm_invariance}
\end{equation}
where the infimum is over unrestricted conditional predictors.
\end{proposition}
Appendix~\ref{app:oracle_mdm_loss} provides the derivation. When the encoded length is constant almost surely, the oracle optimum equals $\Ent(X)$. More generally, the denoising loss together with the sequence-length entropy $\Ent(N_\tau)$ recovers the same source entropy. Tokenization therefore redistributes uncertainty across token predictions without changing the total information to be recovered. This isolates the tokenizer-dependent effect studied next, which arises from the factorization imposed by parallel sampling rather than from the oracle denoising objective itself.

\subsection{Tokenization-Dependent Factorization Error}
\label{sec:tokenization_factorization}
\label{sec:objective}

We now show that the oracle factorization error $\mathcal E_\Pi(\tau)$ depends on the tokenizer,
not only on the unmasking schedule. Existing analyses fix the token distribution and study schedule design~\citep{lavenant2025error,chen2025optimal}. We instead fix the raw source $p_X$ and sampling schedule $\Pi$, and vary the tokenizer. The following proposition expresses this error as the expected sum of conditional total correlations within sampling rounds.

\begin{proposition}[Tokenization-dependent sampling cost]
\label{prop:tokenization_factorization}
For a schedule law $\Pi_n$ independent of token values
conditional on $N_\tau=n$,
\begin{equation}
\mathcal E_\Pi(\tau)
=
\E_{n,\mathcal S}\sum_{k=1}^{K}
\TC_{\tau,n}(Z_{B_k}\mid Z_{O_k}),
\label{eq:error}
\end{equation}
where
$\TC_{\tau,n}(Z_B\mid Z_O)
=\sum_{i\in B}\Ent_{\tau,n}(Z_i\mid Z_O)
-\Ent_{\tau,n}(Z_B\mid Z_O)$.
\end{proposition}
Appendix~\ref{app:factorization-proof} provides the derivation
and learned-marginal error decomposition. Under singleton unmasking such as left-to-right autoregressive generation, each token conditions on all previously generated values and the factorization error is identically zero regardless of tokenization. Parallel rounds can break this invariance: the error equals the expected sum of within-round conditional total correlations, which depend on how the tokenizer distributes source dependence across token variables. Different tokenizers can therefore induce different $\mathcal E_\Pi(\tau)$ under the same schedule law.

Defining the schedule-matched prediction cost
$\mathcal J_\Pi(\tau)
:=\Ent(N_\tau)
+\E_{n,\mathcal S}\sum_{k}\sum_{i\in B_k}
\Ent_{\tau,n}(Z_i\mid Z_{O_k})$
gives
\begin{equation}
\mathcal J_\Pi(\tau)=\Ent(X)+\mathcal E_\Pi(\tau).
\label{eq:objective}
\end{equation}
Since $\Ent(X)$ is fixed, minimizing prediction cost over
tokenizers is equivalent to minimizing factorization error.
We next decompose this error by interaction order to separate
the roles of the tokenizer and the schedule.

\section{How Tokenization Shapes Factorization Error}
\label{sec:profile}\label{sec:fixed-quota-tokenization}
Section~\ref{sec:tokenization_problem} separates denoising information
from parallel factorization error. We now express the error through
token interactions and examine when its pairwise component supports
tokenizer comparison. We compare lossless tokenizers $\tau\in\mathfrak T$ with the same
vocabulary size and $N_\tau(x)=N(x)$ on every source sequence.
This per-example length-matching condition ensures
a common conditional source and identical sampling
geometry across tokenizers, allowing us to isolate
tokenizer-induced interactions from differences in
sequence lengths and schedule weights.
 We condition on a supported $N=n\ge2$ and suppress this conditioning below. Appendix~\ref{app:matched-length} specifies the resulting common source and sampling geometry.

\subsection{An Exact Decomposition at Matched Length}
\label{sec:interaction-decomposition}

Tokenization shapes both pairwise dependence and interactions among larger groups of tokens. We decompose the factorization error by interaction order to separate these tokenizer-induced interactions from weights determined by the sampling policy.

We consider $\Pi_b$, which draws a uniformly random permutation of the $n$ positions and partitions it into consecutive rounds of $b$ tokens, with a possibly shorter final round. At matched length, all tokenizers share the same round sizes. For $2\le r\le n$, define the aggregate order-$r$ interaction $S_r(\tau):=\sum_{A\subseteq[n]:\,|A|=r}I_r(Z_A^\tau)$, where $I_r(Z_A^\tau):=\sum_{\varnothing\ne D\subseteq A} (-1)^{|D|+1}\Ent(Z_D^\tau)$ is the order-$r$ signed co-information. In particular, $I_2(Z_i^\tau,Z_j^\tau)=I(Z_i^\tau;Z_j^\tau)$.

\begin{theorem}[Matched-length interaction decomposition]
\label{thm:interaction-error}
For every $\tau\in\mathfrak T$,
\begin{equation}
\mathcal E_{\Pi_b}(\tau\mid n)
=
\sum_{r=2}^{n}(-1)^r\rho_r(n,b)S_r(\tau),
\label{eq:exact-interaction-expansion}
\end{equation}
where
$\rho_r(n,b)=1-\binom{n}{r}^{-1}
\sum_k |B_k|\binom{|O_k|}{r-1}$
is the probability that the latest occupied round of $r$ specified positions contains at least two of them.
\end{theorem}

Appendix~\ref{app:interaction-hierarchy} provides the proof.

The decomposition separates two complementary design choices: the sampling policy determines how interactions of different orders are weighted, while the tokenizer determines the interactions themselves. At matched length, the weights $\rho_r(n,b)$ are common across tokenizers, so differences in factorization error arise entirely from $S_r(\tau)$. The leading term $\rho_2(n,b)S_2(\tau)$ depends only on pairwise marginals, but higher-order terms can reinforce or offset it. We next examine when pairwise statistics nevertheless suffice for ranking tokenizers.

\subsection{What Pairwise Criteria Capture}
\label{sec:pairwise-scope}

Merge-based tokenizers are constructed through successive merges of
adjacent token pairs, directly controlling which dependencies
are absorbed within a token and which remain between
separately predicted outputs. The second-order component
$\rho_2(n,b)S_2(\tau)$ aggregates mutual information over
all position pairs and connects naturally to this process.
We characterize when ranking tokenizers by $S_2$ preserves
their ordering by the full factorization error.

\begin{proposition}[Stability of pairwise tokenizer comparisons]
\label{prop:pairwise-shared}
Let $\tau_0,\tau_1$ have a common encoded length and positive
$S_2$. For $S_2(\tau)>0$ and $0\le s\le n-2$, define the
normalized conditional response
$g_\tau(s)
=\E_{i,j,O:|O|=s}
I(Z_i^\tau;Z_j^\tau\mid Z_O^\tau)
/\E_{i,j}I(Z_i^\tau;Z_j^\tau)$,
where targets $i,j$ are distinct and uniform and $O$ is a
uniform $s$-subset excluding both. Then for $b\ge2$,
\begin{equation}
\frac{\mathcal E_{\Pi_b}(\tau_1\mid n)}
{\mathcal E_{\Pi_b}(\tau_0\mid n)}
\le
\frac{S_2(\tau_1)}{S_2(\tau_0)}
\bigl[1+\epsilon_b(\tau_1,\tau_0)\bigr],
\label{eq:paired-profile-comparison}
\end{equation}
where $\epsilon_b(\tau_1,\tau_0)$ weights
$[g_{\tau_1}(s)-g_{\tau_0}(s)]_+$ by the sampling schedule
and normalizes by the reference
response Equation~\ref{eq:paired-profile-discrepancy}.
The ranking $S_2(\tau_1)<S_2(\tau_0)$ implies
$\mathcal E_{\Pi_b}(\tau_1\mid n)<\mathcal E_{\Pi_b}(\tau_0\mid n)$
whenever
$S_2(\tau_0)/S_2(\tau_1)-1>\epsilon_b(\tau_1,\tau_0)$.
\end{proposition}

Appendix~\ref{app:pairwise-comparison} provides the proof. The ranking is preserved whenever the pairwise gap
exceeds the response discrepancy; identical responses give
proportional errors even with large higher-order corrections.
We next use adjacent pair statistics as a practical construction
signal without assuming that the discrepancy is negligible.

\section{A Lexical Criterion from Pairwise Dependence}
\label{sec:theory}\label{sec:method}

Section~\ref{sec:profile} shows that pairwise dependence can
preserve tokenizer comparisons under the conditions characterized
there. Turning this observation into a tokenizer, however, requires
a local construction rule. Standard merge-based tokenizers build
their vocabularies incrementally by combining adjacent token pairs,
rather than optimizing the final tokenization globally. We therefore
use the pairwise analysis to define a merge criterion: at each step,
we score adjacent token pairs by how strongly their values are
statistically coupled and merge the highest-scoring pair.

\subsection{WPMI Tokenizer Construction}
\label{sec:projection}\label{sec:boundary}\label{sec:counts}
\begin{figure}[t]
    \centering
    \includegraphics[width=\linewidth]
    {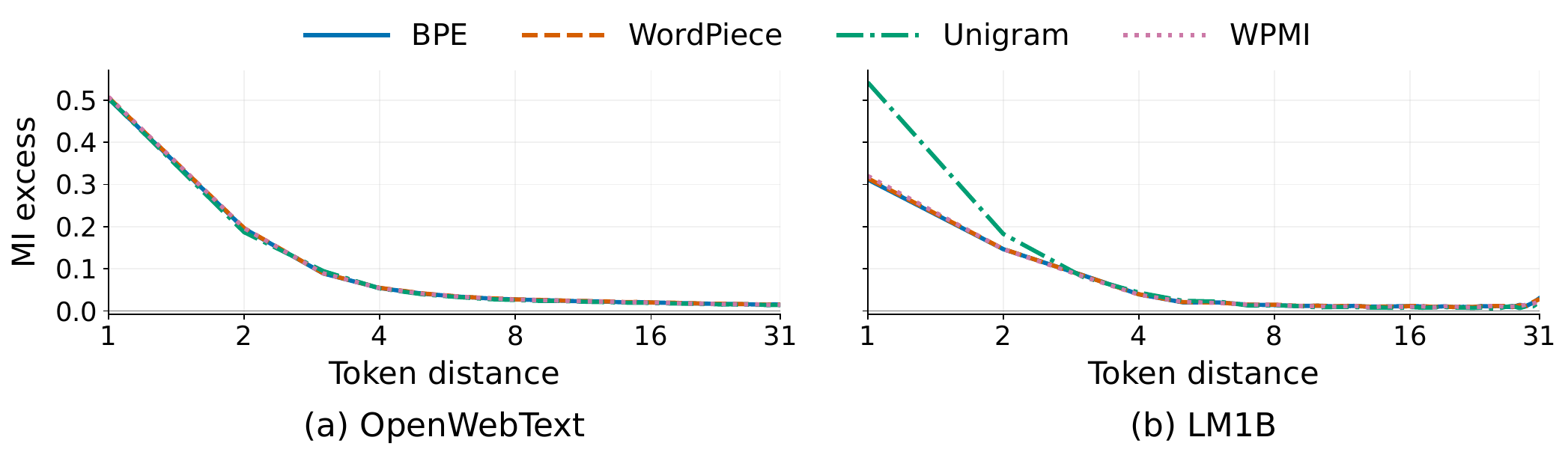}
    \caption{
    \textbf{Distance-wise pairwise mutual information.}
    MI excess across token distances $d=1,\ldots,31$
    on (a) OpenWebText and (b) LM1B for BPE, WordPiece,
    Unigram, and WPMI.
    }
    \label{fig:distance-wise-mi}
\end{figure}

\paragraph{From pairwise dependence to a merge rule.}
Whereas $S_2$ aggregates dependence over all position pairs,
a lexical merge operates only on adjacent tokens.
We therefore aggregate adjacent-pair occurrences across
positions and examples to define a reusable score for
each pair type $(u,v)$.
To examine this restriction, we measure pairwise MI across
token distances $d=1,\ldots,31$ on OpenWebText and LM1B.
As shown in Figure~\ref{fig:distance-wise-mi},
MI is strongest at adjacent positions and decays with distance,
supporting adjacency as a useful local signal, while
nonadjacent dependencies remain nonzero.
Detailed experimental settings and results are provided in
Appendix~\ref{sec:distance-wise-mi}.

Under uniform random-order sampling at common length $n\ge2$
and $b\ge2$, the pair exposure $\rho_2(n,b)>0$ is common to
all position pairs. Multiplying the adjacent count table by
this common factor scales all candidate scores equally and
therefore does not change the merge ranking. We consequently
use ordinary occurrence counts during vocabulary construction,
yielding a merge rule that is independent of the denoising
budget. For variable-length construction corpora, this is a
schedule-agnostic heuristic rather than an exact common exposure
weighting across documents.

For $z^{(m)}=E_\tau(x^{(m)})$ and $n_m=|z^{(m)}|$, collect
\begin{equation}
c(u,v)=\sum_{m=1}^{M}\sum_{j=1}^{n_m-1}
\ind\{z_j^{(m)}=u,z_{j+1}^{(m)}=v\}.
\label{eq:adjacent-counts}
\end{equation}
Let $c_+=\sum_{u,v}c(u,v)>0$,
$c_{\mathrm L}(u)=\sum_v c(u,v)$, and
$c_{\mathrm R}(v)=\sum_u c(u,v)$. The pooled distribution is
$\widehat\mu(u,v)=c(u,v)/c_+$, with marginals
$\widehat\mu_{\mathrm L}=c_{\mathrm L}/c_+$ and
$\widehat\mu_{\mathrm R}=c_{\mathrm R}/c_+$.

\paragraph{From adjacent dependence to a merge score.}
To measure the cost of predicting adjacent token values
independently, consider unrestricted joint and separate
predictors shared across all occurrences. Their count-weighted
negative log-likelihoods are
\begin{equation*}
\mathcal L_{\mathrm J}(q)
=-\sum_{u,v}c(u,v)\log q(u,v),
  \quad\mathcal L_{\mathrm{sep}}(q_{\mathrm L},q_{\mathrm R})
=-\sum_{u,v}c(u,v)
\log[q_{\mathrm L}(u)q_{\mathrm R}(v)].
\end{equation*}
Let $\mathcal L_{\mathrm J}^*$ and
$\mathcal L_{\mathrm{sep}}^*$ denote their minima over
normalized distributions. These are attained at
$q^*=\widehat\mu$,
$q_{\mathrm L}^*=\widehat\mu_{\mathrm L}$, and
$q_{\mathrm R}^*=\widehat\mu_{\mathrm R}$, giving
\begin{equation}
\mathcal L_{\mathrm{sep}}^*-\mathcal L_{\mathrm J}^*
=c_+I_{\widehat\mu}(U;V)
=\sum_{u,v}c(u,v)
\log\frac{\widehat\mu(u,v)}
{\widehat\mu_{\mathrm L}(u)\widehat\mu_{\mathrm R}(v)}.
\label{eq:shared-prediction-contrast}
\end{equation}
We use each pair type's contribution to this gap as its
merge score. Substituting the empirical probabilities yields
\begin{equation}
\widehat{\mathcal W}(u,v)
=c(u,v)\log\frac{c_+c(u,v)}
{c_{\mathrm L}(u)c_{\mathrm R}(v)}.
\label{eq:selection}
\end{equation}
Thus WPMI is occurrence count times pointwise mutual information,
and its sum exactly equals the joint-versus-separate prediction
gap on the adjacent-pair distribution.
Restricting to adjacent pairs and aggregating their occurrences
are construction choices that turn the pairwise analysis into
a reusable lexical merge criterion.

\paragraph{Indexed versus pooled adjacent dependence.}
The derivation above identifies WPMI as a pair type's contribution
to the current pooled joint-versus-separate prediction gap.
Pooling assigns a reusable score to each pair type, whereas the
adjacent component of $S_2(\tau)$ computes MI separately at each
position. For an adjacent occurrence sampled from the corpus,
let $J$ denote its length and position. The two quantities satisfy
\begin{equation}
\begin{aligned}
I(U;V\mid J)-I(U;V)
={}&I((U,V);J)-I(U;J)-I(V;J),
\end{aligned}
\label{eq:indexed-pooled-main}
\end{equation}
which is generally nonzero.
This identity shows that the discrepancy depends on how
joint and marginal token distributions vary across positions.
In sentence-aligned sequences, sentence boundaries occur at
systematic positions, potentially introducing position-dependent
statistics. Sequence packing distributes these boundaries
across positions, allowing us to examine whether reducing
such positional structure brings indexed MI closer to pooled MI.

Using the WPMI tokenizer on 100,000 LM1B test sentences,
we find that packing reduces the absolute indexed--pooled
MI gap from $0.0329$ to $0.0273$ nats ($17\%$),
using the 128 most frequent tokens and an
\texttt{OTHER} category.
This result supports pooling as a practical approximation
to indexed adjacent dependence, while retaining a reusable
score for each pair type.
The theoretical derivation and experimental details are
provided in Appendix~\ref{app:fixed-quota-wpmi}
and Appendix~\ref{sec:packing-mi}.

{
\paragraph{One-step effect on pooled MI.}
The WPMI criterion is derived from each pair's contribution
to the current pooled prediction gap. However, selecting a
high-contribution pair does not necessarily imply that merging
it reduces the gap, since a merge also changes neighbouring
pair distributions and their marginals. To clarify how the proposed criterion relates to the actual effect of merging, we characterize the one-step change in pooled MI and derive a sufficient condition for its reduction.

\begin{proposition}[One-step WPMI merge and pooled-MI reduction]
\label{prop:wpmi-one-step-main}
Consider complete substitution of a distinct-token pair
$(u_\star,v_\star)$, with
$r_\star:=c(u_\star,v_\star)$ and
$c_+'=c_+-r_\star>0$.
Let $I$ and $I'$ denote pooled MI before and after merging,
and let $I^-$ denote pooled MI conditioned on excluding
the selected pair.

Define $D_\star:=c_+I-c_+'I^-$ and
$\Gamma_\star:=c_+'(I'-I^-)$.
Then $\Gamma_\star\ge0$ and
\begin{equation}
\begin{aligned}
c_+I-c_+'I'&=D_\star-\Gamma_\star,\\
|D_\star-\widehat{\mathcal W}(u_\star,v_\star)|&<r_\star.
\end{aligned}
\label{eq:wpmi-one-step-main}
\end{equation}
Consequently, writing $\mathrm{pmi}_\star$ for the
selected pair's pointwise mutual information,
\begin{equation}
\mathrm{pmi}_\star\ge I+1+\frac{\Gamma_\star}{r_\star}
\quad\Longrightarrow\quad I'<I.
\label{eq:wpmi-descent-main}
\end{equation}
\end{proposition}

\paragraph{Proof sketch.}
We decompose the merge effect into boundary removal $D_\star$
and contextual correction $\Gamma_\star\ge0$.
The former differs from WPMI by less than one nat per replacement,
while the latter is nonnegative by data processing.
Accounting for the reduced boundary count yields the sufficient
condition. Details are in Appendix~\ref{app:one-step-pooled-mi}.

For a stationary first-order Markov token stream without
document-boundary effects, $\Gamma_\star=0$ at the population
level under complete substitution, simplifying the condition to
$\mathrm{pmi}_\star\ge I+1$. The correction need not vanish
for finite documents.
Thus, WPMI captures the direct effect of absorbing
adjacent-token dependence into a single token, providing
a theoretical justification for its use as a local
merge criterion. This is a conditional guarantee,
not universal monotonicity or a guarantee for the
full factorization error.
}

\paragraph{Vocabulary construction.}
Starting from a byte vocabulary, we repeatedly select the
highest-scoring feasible pair, introduce a reversible token,
and substitute left to right without overlaps. Counts and
marginals are recomputed after each merge; retaining all entries
gives $|V_{\tau_0}|+B$ entries after $B$ additions
(Appendix~\ref{app:optimization}).

\paragraph{What WPMI prioritizes.}
\label{sec:wpmi-properties}
WPMI combines association with occurrence mass. A frequent pair
scores zero when its joint probability equals the product of its
marginals, while a pair's normalized contribution vanishes as its
relative frequency goes to zero, even if its PMI diverges.
The marginals come from the adjacent table rather than the
single-token counts used by WordPiece. The score is independent
of the denoising budget.

\section{Experiments}
\label{sec:experiments}

We first examine compression and per-example encoded lengths
before comparing held-out prediction loss and generation across
denoising budgets. Corpus-level merge diagnostics evaluate the
local signal used by the construction.

\subsection{Experimental Setup}
\label{sec:exp-setup}

\paragraph{Training details.}
We conduct experiments on the One Billion Word Benchmark (LM1B)~\citep{chelba2013one} and OpenWebText (OWT)~\citep{Gokaslan2019OpenWeb}. Following prior masked diffusion work~\citep{sahoo2024simple}, we use a 170M-parameter diffusion transformer with rotary positional embeddings. We train on LM1B for 1M steps with a sequence length of 128 tokens and on OWT for 100K steps with a sequence length of 1024 tokens. All runs use a batch size of 512. Evaluation uses the standard LM1B test split. For OWT, we reserve the last 100K documents as a held-out validation set following the same evaluation protocol. Appendix~\ref{app:exp-checkpoints} records the specified settings.

\paragraph{Evaluation metrics.}
We report bits per byte (BPB) by dividing the sequence-summed
denoising loss by the total raw bytes and $\log 2$. BPB
measures prediction loss conditional on encoded length.
For zero-shot evaluation, we take models trained on
OpenWebText and evaluate BPB on held-out evaluation splits of
PTB~\citep{marcus1993building},
WikiText~\citep{merity2016pointer},
LM1B~\citep{chelba2013one},
LAMBADA~\citep{paperno2016lambada},
AG News~\citep{zhang2015character}, and the PubMed and arXiv subsets of Scientific Papers~\citep{cohan2018discourse}. We detokenize each
dataset and wrap sequences to 1024 tokens without
interleaving end-of-sequence markers. Generative perplexity
(Gen.\ PPL) is the exponential of the average
reference-token negative log-likelihood of decoded samples,
using GPT-2 Large~\citep{radford2019language} as the fixed
evaluator. Lower values
are better for both metrics. Compression ratio (CR) is the ratio of
total raw bytes to total encoded tokens.  Appendix~\ref{app:exp-language-details} specifies the
evaluation and aggregation procedures.

\paragraph{Tokenizers.}
We compare byte-based BPE, WordPiece, Unigram and WPMI to analyze how tokenization affects language modeling and parallel generation. All tokenizers use 50,000 vocabulary entries on both LM1B and OWT. This fixes the vocabulary budget while allowing segmentation and compression to vary across methods.

\subsection{Comparable compression and model fit}
\label{sec:exp-language}

We first verify that the tokenizers provide a controlled comparison by measuring compression and held-out prediction quality. Comparable BPB provides a useful baseline, but does not eliminate differences in prediction error under the generation schedule. The nonzero length gaps also mean that this experimental comparison only approximates the per-example length-matching condition in Section~\ref{sec:profile}.

BPE, WordPiece, and WPMI achieve similar compression on both datasets, with BPE-relative length gaps below 3\%. Test BPB is also broadly comparable: on LM1B, all four methods fall within 1.1133--1.1603, and on OWT, BPE and WPMI are nearly identical at 1.0831 and 1.0850. WordPiece has a higher loss of 1.1307 on OWT despite similar compression, indicating that matching token budgets alone does not ensure matching model fit.

We further evaluate zero-shot BPB on seven datasets using the OWT-trained models (Table~\ref{tab:zero-shot-bpb}). BPE achieves the best overall zero-shot BPB, but the gaps among tokenizers remain modest. WordPiece, Unigram, and WPMI achieve broadly comparable results, suggesting similar model fit beyond the training corpus.

Together, the test and zero-shot results provide a model-fit baseline for the generation comparison. In particular, WPMI does not exhibit an overall advantage over BPE in either evaluation. We next examine whether broadly comparable model fit nevertheless leads to different generation quality as more tokens are sampled in parallel.

\begin{table*}[t]
\centering
\small
\setlength{\tabcolsep}{4pt}
\caption{\textbf{Zero-shot BPB of OWT-trained models.}
We evaluate each tokenizer on seven out-of-domain datasets
without further training or adaptation. Lower is better, and
the best result in each column is shown in bold.}
\label{tab:zero-shot-bpb}

\begin{tabular*}{\textwidth}{@{\extracolsep{\fill}}lrrrrrrr@{}}
\toprule
Tokenizer & PTB & WikiText & LM1B & LAMBADA &
AG News & PubMed & arXiv\\
\midrule
BPE       & \textbf{1.5249} & \textbf{1.1637} & \textbf{1.3829} & \textbf{1.4630} & 1.4295 & 1.3212 & 1.4234\\
WordPiece & 1.5768 & 1.2153 & 1.4356 & 1.5142 & 1.5420 & 1.3469 & 1.4951\\
Unigram   & 1.5566 & 1.1762 &  1.3910 & 1.4698 & \textbf{1.4200} &1.3060 & \textbf{1.4113}\\
WPMI      & 1.5488 & 1.1758 & 1.3984 & 1.4718 & 1.4590 & \textbf{1.2833} & 1.4162\\
\bottomrule
\end{tabular*}
\vspace{-15pt}
\end{table*}

\begin{table}[t]
\centering
\small
\setlength{\tabcolsep}{3pt}
\caption{\textbf{Compression and test BPB with 50K vocabulary entries.}
CR is raw bytes per token; Gap is the BPE-relative length gap (\%).}
\label{tab:tokenization-prediction}
\begin{tabular*}{0.70\linewidth}{@{\extracolsep{\fill}}lrrr@{}}
\toprule
Tokenizer & CR & Gap (\%) & Test BPB $\downarrow$\\
\midrule

\multicolumn{4}{@{}l}{\textit{LM1B}}\\
\cmidrule(lr){1-4}
BPE       & 4.820 & 0.00 & 1.1133\\
WordPiece & 4.810 & 0.56 & 1.1171\\
Unigram   & 4.638 & 4.70 & 1.1603\\
WPMI      & 4.735 & 2.35 & 1.1314\\

\midrule
\multicolumn{4}{@{}l}{\textit{OWT}}\\
\cmidrule(lr){1-4}
BPE       & 4.493 & 0.00 & 1.0831\\
WordPiece & 4.480 & 0.48 & 1.1307\\
Unigram   & 4.404 & 2.19 & 1.0783\\
WPMI      & 4.411 & 1.94 & 1.0850\\

\bottomrule
\end{tabular*}
\end{table}

\subsection{Parallel Generation}
\label{sec:exp-generation}

We now examine whether their behavior diverges under parallel generation. Reducing the number of denoising steps $K$ increases parallelism and can increase factorization error by exposing more within-round dependence; the error is nondecreasing under nested coarsening of a common schedule. Table~\ref{tab:generation-quality} reports Gen.\ PPL and entropy across denoising budgets $K$ on OWT.

At aggressive parallelism ($K\le128$), WPMI achieves the lowest Gen.\ PPL, with the largest margin at $K=32$ (118.83 vs.\ 138.83 for BPE). A crossover occurs around $K=256$, beyond which BPE and WordPiece achieve lower Gen.\ PPL. A possible contributor to this crossover is variation in learned-model prediction quality (Table~\ref{tab:tokenization-prediction}), although held-out BPB does not isolate the learned-marginal error under a particular generation schedule. Gen.\ PPL is evaluated by GPT-2 Large on retokenized decoded text; evaluator preferences may also affect the ranking, but the generator's original token boundaries do not enter the evaluator directly.

WPMI has the highest reported entropy from $K=64$ onward. We treat entropy as a descriptive statistic rather than a standalone measure of text quality. The separation in Gen.\ PPL at small $K$ and the change in ranking at larger $K$ are consistent with the role of tokenizer-induced interactions described in Section~\ref{sec:profile}. These learned-generation metrics do not by themselves isolate oracle factorization error or rule out evaluator bias. The direct oracle-error evaluations in Appendix~\ref{sec:direct-factorization} complement this comparison.

\begin{table}[t]
  \centering
  \small
  \vspace{-20pt}
  \caption{\textbf{Parallel generation across denoising budgets on OWT.}
  Gen.\ PPL and Entropy are reported for varying numbers
  of denoising steps $K$. Lower Gen.\ PPL is better; the highest entropy in each column is highlighted for comparison.}
  \label{tab:generation-quality}
  \resizebox{\linewidth}{!}{%
  \begin{tabular}{@{}l*{7}{r}@{\hspace{7pt}}!{\vrule width 0.5pt}@{\hspace{7pt}}*{7}{r}@{}}
  \toprule
  Tokenizer
  & \multicolumn{7}{c}{Gen.\ PPL $\downarrow$}
  & \multicolumn{7}{c}{Entropy}\\
  \cmidrule(lr){2-8}
  \cmidrule(l){9-15}
  $K$
  & 16 & 32 & 64 & 128 & 256 & 512 & 1024
  & 16 & 32 & 64 & 128 & 256 & 512 & 1024\\
  \midrule
  \addlinespace[2pt]
  BPE
  & 235.62 & 138.83 & 98.28 & 78.20 & 64.08 & \textbf{52.78} & 42.88
  & \textbf{5.745} & \textbf{5.671} & 5.604 & 5.541 & 5.460 & 5.384 & 5.284\\
  WordPiece
  & 236.73 & 144.60 & 102.65 & 78.72 & \textbf{63.86} & 53.16 & \textbf{42.39}
  & 5.737 & 5.667 & 5.602 & 5.520 & 5.446 & 5.376 & 5.273\\
  Unigram
  & 225.59 & 133.44 & 99.28 & 79.09 & 65.50 & 52.87 & 44.25
  & 5.736 & 5.658 & 5.582 & 5.521 & 5.452 & 5.373 & 5.290\\
  WPMI
  & \textbf{219.85} & \textbf{118.83} & \textbf{92.45} & \textbf{72.30} & 67.16 & 55.28 & 45.32
  & 5.742 & 5.670 & \textbf{5.609} & \textbf{5.543} & \textbf{5.471} & \textbf{5.392} & \textbf{5.303}\\
  \bottomrule
  \end{tabular}%
  }
  \vspace{-15pt}
\end{table}

\section{Related Work}
\label{app:related-work}

\paragraph{Discrete diffusion and factorization analysis.}
Discrete diffusion models define categorical corruption processes and learn to reverse them through iterative denoising~\citep{hoogeboom2021argmax,austin2021structured,campbell2022continuous}. Masked diffusion models, which use an absorbing mask state, have shown particular promise for language modeling~\citep{sahoo2024simple,lou2023discrete,shi2024simplified}. A central challenge is factorization error from independent parallel sampling. \citet{lavenant2025error} decompose this error into a learned-conditional component and a schedule-dependent factorization cost, and \citet{chen2025optimal} study schedule-dependent error through information profiles. Both hold the token distribution fixed and vary the sampling policy. We instead fix the sampling policy and vary the tokenizer to study how the definition of tokens itself shapes factorization error.

\paragraph{Modeling and sampling dependencies.}
Several approaches aim to capture dependencies discarded by independent parallel sampling. Copula-based correction~\citep{liu2025discrete}, residual-energy models~\citep{xu2025energy}, and latent-variable augmentation~\citep{shariatian2025latent} introduce additional model components to approximate the joint distribution beyond factorized marginals. Orthogonally, dependency-aware samplers modify which positions are updated together: JYS~\citep{park2025jump} optimizes the allocation of sampling timesteps, APD~\citep{israel2026accelerating} reintroduces sequential conditioning via an autoregressive auxiliary model, and PUNT~\citep{azangulov2025parallel} selects approximately conditionally independent positions. Distillation methods offer yet another route to few-step generation~\citep{hayakawa2024distillation,zhang2026t3d,yoo2026infinite}. All of these modify the model or the sampling procedure while operating on a fixed set of token variables.

\paragraph{Representation and tokenization.}
Tokenizer design has been studied primarily through compression and downstream performance \citep{bostrom2020byte,chizhov2024bpe}, and BLT \citep{pagnoni2025byte} groups bytes into variable-length patches using predictive entropy. More directly related to diffusion, Zonkey \citep{rozental2026zonkey} and Dynamic Chunking \citep{zhu2026dynamic} adapt segmentation or chunk structure for diffusion-based generation. Our work differs in providing a theoretical characterization of how tokenization affects parallel factorization error through an exact interaction-order decomposition.

\section{Conclusion}
Motivated by the use of autoregressive-model tokenizers in discrete diffusion language models, we study tokenization as a design variable that shapes the dependencies exposed to independent parallel sampling. We show that lossless tokenizers can share the same oracle denoising objective while inducing different errors under parallel sampling, and derive an interaction-order decomposition that separates tokenizer-induced dependencies from schedule-dependent exposure. Empirically, tokenizers with similar compression and prediction quality exhibit substantially different behavior under aggressive parallel generation, with WPMI improving generation quality at small denoising budgets. These results suggest that tokenization should be treated as an integral part of discrete diffusion model design.
\label{sec:main-end}

\bibliography{iclr2027_conference}
\bibliographystyle{iclr2027_conference}
\clearpage
\appendix

\section{Oracle Loss, Sampling Error, and Decoding}
\label{app:process}
All expectations use the raw-source law in
Section~\ref{sec:preliminaries}. Length sums include only supported
values. Length matching is not required in this section.

\subsection{From Diffusion Time to Unmasking Schedules}
\label{app:reverse-sampling}
For a supported masked input $z_t$ with visible set $O$ and
$0<\alpha_t<1$, independent masking gives
\[
q_t(z_t\mid z)
=\alpha_t^{|O|}(1-\alpha_t)^{n-|O|}
\ind\{z_O=(z_t)_O\}.
\]
The masking factor cancels in Bayes' rule. Thus, for $i\notin O$,
\begin{equation}
\Prob(Z_i=v\mid N_\tau=n,Z_t=z_t,t)
=p_{\tau,n}(Z_i=v\mid Z_O=(z_t)_O).
\label{eq:oracle_denoiser_conditional}
\end{equation}
The oracle therefore depends on the indexed visible tokens rather
than diffusion time. At full masking it is the length-conditioned
marginal. In particular, neither the mask pattern
$M_t$ nor the time $t$ supplies information about $Z$ beyond the
visible tokens $Z_O$; the length $n$ is the only side information
available to the sampler.

Following \citet{zheng2025masked}, the continuous-time reverse
process can be represented by successive single-position unmasking
events. Each event reveals a uniformly selected masked position.
Event times can be omitted for an oracle or another time-independent
predictor; a time-dependent predictor retains them. The state is the
full masked sequence, not its mask count alone.
Grouping a uniform order into prescribed-size rounds gives the
policies studied in Section~\ref{sec:profile}. Independent predictions
within a round use the same visible context. This batching is an
approximation, not an exact time reparameterization.

\subsection{Oracle Denoising Loss}
\label{app:oracle_mdm_loss}
\begin{proof}[Proof of Proposition~\ref{prop:oracle_mdm_loss}]
Fix a supported length $n\ge1$; the empty-sequence contribution at $n=0$ is zero.
By
\eqref{eq:oracle_denoiser_conditional}, the unrestricted optimum at a
masked target $i$ is the conditional entropy
$\Ent_{\tau,n}(Z_i\mid Z_O)$.
Let $s=|O|$ and set
$u=1-\alpha_t$. The integrated coefficient of this query in
\eqref{eq:mdm_objective} is
\begin{equation}
\int_0^1 u^{n-s-1}(1-u)^s\,du
=\frac{s!(n-s-1)!}{n!}
=\frac{1}{n\binom{n-1}{s}}.
\label{eq:integrated-mask-query}
\end{equation}
This is the probability that a uniform permutation places exactly
$O$ before $i$.
Summing over targets and visible sets therefore
averages the entropy chain rule and gives $\Ent_{\tau,n}(Z)$.
Explicitly, write $w_n(i,O)$ for the coefficient in
\eqref{eq:integrated-mask-query}, let $\sigma$ be a uniformly random
permutation of $[n]$, and let
$\sigma_{<k}=\{\sigma(1),\dots,\sigma(k-1)\}$. The event
$\{\sigma(s+1)=i,\ \sigma_{<s+1}=O\}$ has probability $w_n(i,O)$, so
the oracle value of \eqref{eq:mdm_objective} at length $n$ satisfies
\begin{equation}
\sum_{i\in[n]}\ \sum_{O\subseteq[n]\setminus\{i\}}
w_n(i,O)\,\Ent_{\tau,n}(Z_i\mid Z_O)
=\E_\sigma\Bigl[\sum_{k=1}^{n}
\Ent_{\tau,n}\bigl(Z_{\sigma(k)}\mid Z_{\sigma_{<k}}\bigr)\Bigr]
=\Ent_{\tau,n}(Z),
\label{eq:permutation-chain-rule}
\end{equation}
where the last equality holds because the inner sum
equals $\Ent_{\tau,n}(Z)$ for every $\sigma$ by the chain rule.
The oracle integrand after the change of variables is bounded by
$n\log|V_\tau|$, so finite source support also makes the length
average finite.
Averaging over $n$ gives
$\mathcal L_{\mathrm{MDM}}^*(\tau)
=\sum_n p_\tau^N(n)\Ent_{\tau,n}(Z)=\Ent(Z^\tau\mid N_\tau)$,
which holds for any tokenizer.

Deterministic lossless encoding is injective on the source support,
and sequence length is a function of the encoding. Hence
\[
\Ent(X)=\Ent(Z^\tau)
=\Ent(N_\tau)+\sum_n p_\tau^N(n)\Ent_{\tau,n}(Z).
\]
Combining the identities proves
\[
\mathcal L_{\mathrm{MDM}}^*(\tau)
=\Ent(X)-\Ent(N_\tau).
\]
The objective sums over positions. Per-token normalization defines
a different quantity.
\end{proof}

\paragraph{Role of the tokenizer assumptions.}
The derivation of
$\mathcal L_{\mathrm{MDM}}^*(\tau)=\Ent(Z^\tau\mid N_\tau)$
does not require deterministic or lossless encoding.
These assumptions are used to establish $\Ent(Z^\tau)=\Ent(X)$.
Since $N_\tau=|Z^\tau|$ is a function of $Z^\tau$,
\begin{equation}
\mathcal L_{\mathrm{MDM}}^*(\tau)
=\Ent(Z^\tau)-\Ent(N_\tau)
=\Ent(X)+\Ent(Z^\tau\mid X)-\Ent(X\mid Z^\tau)-\Ent(N_\tau).
\label{eq:oracle-general-identity}
\end{equation}
The segmentation entropy $\Ent(Z^\tau\mid X)$
vanishes for a deterministic encoder and can be positive under stochastic
segmentation (e.g., BPE-dropout or Unigram subword sampling). The
reconstruction loss $\Ent(X\mid Z^\tau)$ vanishes for a lossless
encoder and is positive when encoding discards information. Under the
assumptions of Section~\ref{sec:preliminaries} both terms are zero,
so the encoded-length entropy is the only quantity separating the
oracle loss from $\Ent(X)$; by
\eqref{eq:oracle_denoiser_conditional}, no further term arises from
the diffusion process itself.

\paragraph{Endpoints and length information.}
The identity uses the full-noise endpoints $\alpha_0=1$ and
$\alpha_1=0$. If the oracle integral is restricted to
$u\in[\varepsilon_0,1-\varepsilon_1]$, where
$\varepsilon_0,\varepsilon_1\ge0$ and
$\varepsilon_0+\varepsilon_1<1$, the same integrand bound gives
\begin{equation}
\begin{aligned}
0&\le \Ent(X)-\Ent(N_\tau)
-\mathcal L_{\mathrm{MDM},\varepsilon}^*(\tau)\\
&\le(\varepsilon_0+\varepsilon_1)
\E[N_\tau]\log|V_\tau|.
\end{aligned}
\label{eq:oracle-endpoint-bound}
\end{equation}
This bounds omitted denoising loss, not a finite-endpoint ELBO with
unchanged boundary terms. In particular, $\alpha_1>0$ does not give
an exactly all-mask terminal law.
Under per-example length matching, $\Ent(N_\tau)=\Ent(N)$ is common
and $\Ent_{\tau,n}(Z)=\Ent(X\mid N=n)$. The length entropy vanishes
only when the encoded length is constant almost surely.

\subsection{Factorization Cost and Learned-Marginal Error}
\label{app:factorization-proof}
\begin{proof}[Proof of Proposition~\ref{prop:tokenization_factorization}]
Complete oracle conditionals at source-null histories by fixed
normalized kernels. Successive summation over blocks in reverse
order then normalizes the factorized law. Define
\begin{align}
P_\tau(n,\mathcal S,z)
&=p_\tau^N(n)\Pi_n(\mathcal S)p_{\tau,n}(z),\notag\\
Q_{\tau,\Pi}(n,\mathcal S,z)
&=p_\tau^N(n)\Pi_n(\mathcal S)
\prod_k\prod_{i\in B_k}p_{\tau,n}(z_i\mid z_{O_k}).
\label{eq:processes}
\end{align}
The length and schedule factors cancel in the likelihood ratio.
Using the block chain rule,
\begin{align*}
\mathcal E_\Pi(\tau)
&=\KL(P_\tau\|Q_{\tau,\Pi})\\
&=\E_{n,\mathcal S}\sum_k
\left[
\sum_{i\in B_k}\Ent_{\tau,n}(Z_i\mid Z_{O_k})
-\Ent_{\tau,n}(Z_{B_k}\mid Z_{O_k})
\right]\\
&=\E_{n,\mathcal S}\sum_k
\TC_{\tau,n}(Z_{B_k}\mid Z_{O_k}).
\end{align*}
The joint block entropies sum to $\Ent_{\tau,n}(Z)$.
Adding $\Ent(N_\tau)$ gives
$\mathcal J_\Pi(\tau)=\Ent(X)+\mathcal E_\Pi(\tau)$.
Singleton rounds have zero conditional total correlation and
recover the exact probability chain rule, including the
length-conditioned left-to-right factorization.
\end{proof}

For normalized learned conditionals $q_i$ and a length model $q_N$,
let
\[
Q_{\tau,\Pi}^{q}(n,\mathcal S,z)
=q_N(n)\Pi_n(\mathcal S)
\prod_k\prod_{i\in B_k}q_i(z_i\mid n,\mathcal S,z_{O_k}).
\]
Adding and subtracting the oracle log probabilities yields
\begin{multline}
\KL(P_\tau\|Q_{\tau,\Pi}^{q})
=\mathcal E_\Pi(\tau)+\KL(p_\tau^N\|q_N)\\
+\E_{n,\mathcal S,Z}\sum_k\sum_{i\in B_k}
\KL\!\left(
p_{\tau,n}(\cdot\mid Z_{O_k})
\middle\|q_i(\cdot\mid n,\mathcal S,Z_{O_k})
\right).
\label{eq:learned-structural-separation}
\end{multline}
Here $(n,\mathcal S,Z)\sim P_\tau$. All additional terms are
nonnegative and may be infinite under support mismatch. This
identity concerns schedule-retaining process KL. It does not
identify the training NELBO or reference-model generative
perplexity with $\mathcal E_\Pi$.

\section{Tokenization-Dependent Factorization Error}
\label{app:fixed-quota-proof}

\subsection{The Common Conditional Source}
\label{app:matched-length}
The controlled comparison uses one encoded-length function on the
common raw source:
\begin{equation}
N_\tau(x)=N(x)
\qquad
(\tau\in\mathfrak T,\ x\in\operatorname{supp}(p_X)).
\label{eq:matched-length}
\end{equation}
Every encoder therefore conditions on the same raw population at
$N=n$, although its pushforward $p_{\tau,n}$ may differ.
Equal length distributions alone are insufficient because they may
assign lengths to different raw examples. At a common length, the
position canvas, prescribed round sizes, and sampling weights are
shared. For $\Pi_b$, the number of rounds is $\lceil n/b\rceil$.
Neither identical coverage fluctuations nor equal wall-clock cost
is implied.

\subsection{Proof of the Interaction Decomposition}
\label{app:interaction-hierarchy}
Fix $N=n\ge2$ and suppress conditioning. The proof allows any
prescribed positive round sizes under a uniform random order.
Write $s_k=|O_k|$ and $m_k=|B_k|$.
For nonempty subsets, the signed co-information convention and its inversion are
\begin{align}
I_{|A|}(Z_A)
&=\sum_{\varnothing\ne D\subseteq A}
(-1)^{|D|+1}\Ent(Z_D),
\label{eq:coinformation-definition}\\
\Ent(Z_D)
&=\sum_{\varnothing\ne A\subseteq D}
(-1)^{|A|+1}I_{|A|}(Z_A).
\label{eq:entropy-inversion}
\end{align}
Thus $I_1(Z_i)=\Ent(Z_i)$,
$I_2(Z_i,Z_j)=I(Z_i;Z_j)$, and
$I_3(Z_i,Z_j,Z_\ell)=I(Z_i;Z_j)-I(Z_i;Z_j\mid Z_\ell)$.
The inversion follows by substitution: the coefficient of
$\Ent(Z_C)$ is
\[
\sum_{C\subseteq A\subseteq D}(-1)^{|A|+|C|}
=\ind\{C=D\}.
\]

\begin{proof}[Proof of Theorem~\ref{thm:interaction-error}]
For a fixed schedule, entropy inversion gives
\[
\Ent(Z_i\mid Z_{O_k})
=\sum_{\substack{A\subseteq O_k\cup\{i\}\\i\in A}}
(-1)^{|A|+1}I_{|A|}(Z_A).
\]
Let $k_A=\max\{k:A\cap B_k\ne\varnothing\}$.
The interaction on $A$ appears exactly once in the prediction
entropy sum when $|A\cap B_{k_A}|=1$: its last position is predicted
after all other positions in $A$. It does not appear when the last
occupied round contains at least two positions in $A$.
Subtracting the joint entropy therefore yields
\begin{align}
&\KL\!\left(p_{\tau,n}\middle\|
 p_{\tau,\mathcal S}^{\parallel}(\cdot\mid n)\right)\notag\\
&\quad=\sum_k\sum_{i\in B_k}
\Ent(Z_i\mid Z_{O_k})-\Ent(Z)\notag\\
&\quad=\sum_{\substack{A\subseteq[n]\\|A|\ge2}}
(-1)^{|A|}\ind\{|A\cap B_{k_A}|\ge2\}I_{|A|}(Z_A).
\label{eq:fixed-schedule-interactions}
\end{align}
These are signed coefficients, not separate nonnegative penalties.

For a fixed $r$-subset $A$, its permutation ranks are a uniform
$r$-subset of $[n]$. Exactly $m_k\binom{s_k}{r-1}$ rank sets have
one member in round $k$ and all other members earlier. Hence, for
the fixed-$b$ size vector,
\begin{equation}
\rho_r(n,b)
=\Prob_{\mathcal S}(|A\cap B_{k_A}|\ge2)
=1-\frac{\sum_k m_k\binom{s_k}{r-1}}{\binom nr}.
\label{eq:all-order-collision}
\end{equation}
The probability depends on $r$ and the size vector, not on $A$.
Averaging \eqref{eq:fixed-schedule-interactions} gives
\[
\mathcal E_{\Pi_b}(\tau\mid n)
=\sum_{r=2}^n(-1)^r\rho_r(n,b)S_r(\tau).
\]
No interaction orders are truncated.
\end{proof}

For $r=2$, the event is co-generation of the two positions.
With $\ell=n-b\lfloor n/b\rfloor$,
\begin{equation}
\rho_2(n,b)
=\frac{\sum_k\binom{m_k}{2}}{\binom n2}
=\frac{b-1}{n-1}
-\frac{\ell(b-\ell)}{n(n-1)}.
\label{eq:pair-remainder-exact}
\end{equation}
This includes a shortened last round and remains valid for $b\ge n$.
Singleton sampling has $\rho_r(n,1)=0$. A single all-token round
has $\rho_r=1$ for $r\ge2$ and error $\TC(Z)$.

\paragraph{Weaker control from equal compression.}
On a common source with $\E|X|>0$, define
$\operatorname{CR}(\tau)=\E|X|/\E N_\tau$.
Equal compression fixes only the mean encoded length
$\E N_\tau=\nu>0$. For integer $b\ge1$ and
$K_\tau=\lceil N_\tau/b\rceil$,
\begin{equation}
\frac{\nu}{b}\le\E K_\tau\le\frac{\nu+b-1}{b},
\qquad
|\E K_\tau-\E K_{\tau'}|\le\frac{b-1}{b}<1.
\label{eq:compression-call-bound}
\end{equation}
Indeed, $U_\tau=bK_\tau-N_\tau$ satisfies $0\le U_\tau\le b-1$
and $b\E K_\tau=\nu+\E U_\tau$.
For unequal mean lengths, the same argument gives
\begin{equation}
|\E K_\tau-\E K_{\tau'}|
\le\frac{|\E N_\tau-\E N_{\tau'}|+b-1}{b}.
\label{eq:compression-tolerance}
\end{equation}
These are average-call bounds for fixed $b$.

\subsection{Pairwise Calibration and Tokenizer Comparisons}
\label{app:pairwise-comparison}
\label{app:shared-information}
\label{app:schedules}
Fix $N=n\ge2$ and define
\begin{equation}
h_\tau(s)=\E_{i,O:\,|O|=s}
\Ent(Z_i^\tau\mid Z_O^\tau),
\qquad
d_\tau(s)=h_\tau(s)-h_\tau(s+1).
\label{eq:profile}
\end{equation}
The target is uniform and the visible set excludes it.
The ranges are $0\le s\le n-1$ for $h_\tau$ and
$0\le s\le n-2$ for $d_\tau$.
Adding a uniformly selected hidden position gives
\[
d_\tau(s)
=\E_{i,j,O:\,|O|=s}
I(Z_i^\tau;Z_j^\tau\mid Z_O^\tau)\ge0,
\qquad
d_\tau(0)=\frac{S_2(\tau)}{\binom n2}.
\]
Thus $g_\tau(s)=d_\tau(s)/d_\tau(0)$ when $S_2(\tau)>0$.

For prescribed round sizes, set $s_k=|O_k|$, $s_{K+1}=n$, and
$a_\Pi(s)=s_{k+1}-1-s$ for $s_k\le s<s_{k+1}$.
All sums over $s$ below range from $0$ to $n-2$.
The entropy chain rule averaged over a uniform order gives
$\sum_{s=0}^{n-1}h_\tau(s)=\Ent(Z^\tau)$ and
\begin{equation}
\mathcal E_\Pi(\tau\mid n)
=\sum_k|B_k|h_\tau(s_k)-\Ent(Z^\tau)
=\sum_s a_\Pi(s)d_\tau(s).
\label{eq:profile-weights}
\end{equation}
This is the random-order information-profile identity of
\citet{lavenant2025error}. Within each round,
\[
|B_k|h(s_k)-\sum_{j=s_k}^{s_{k+1}-1}h(j)
=\sum_{s=s_k}^{s_{k+1}-2}(s_{k+1}-1-s)d(s).
\]
For fixed $b$, write $a_b=a_{\Pi_b}$ and $\mathcal P_b(\tau\mid n):=\rho_2(n,b)S_2(\tau)$. Since
$\sum_s a_b(s)=\sum_k\binom{|B_k|}{2}
=\rho_2(n,b)\binom n2$, for $b\ge2$ and $S_2(\tau)>0$,
\begin{equation}
\frac{\mathcal E_{\Pi_b}(\tau\mid n)}
{\mathcal P_b(\tau\mid n)}
=\frac{\sum_s a_b(s)g_\tau(s)}{\sum_s a_b(s)}.
\label{eq:pairwise-profile-calibration}
\end{equation}

\begin{proof}[Proof of Proposition~\ref{prop:pairwise-shared}]
For positive $S_2(\tau_0),S_2(\tau_1)$, define
\begin{equation}
\epsilon_b(\tau_1,\tau_0)
=\frac{\sum_s a_b(s)
[g_{\tau_1}(s)-g_{\tau_0}(s)]_+}
{\sum_s a_b(s)g_{\tau_0}(s)},
\qquad [x]_+=\max\{x,0\}.
\label{eq:paired-profile-discrepancy}
\end{equation}
The denominator is positive because $g_{\tau_0}(0)=1$ and
$a_b(0)=\min\{b,n\}-1>0$.
Equation~\eqref{eq:profile-weights} gives
\begin{align*}
\frac{\mathcal E_{\Pi_b}(\tau_1\mid n)}
{\mathcal E_{\Pi_b}(\tau_0\mid n)}
&=\frac{S_2(\tau_1)}{S_2(\tau_0)}
\frac{\sum_s a_b(s)g_{\tau_1}(s)}
{\sum_s a_b(s)g_{\tau_0}(s)}\\
&\le\frac{S_2(\tau_1)}{S_2(\tau_0)}
[1+\epsilon_b(\tau_1,\tau_0)].
\end{align*}
The inequality follows from
$g_1(s)\le g_0(s)+[g_1(s)-g_0(s)]_+$ and $a_b(s)\ge0$.
If $S_2(\tau_0)/S_2(\tau_1)-1>\epsilon_b(\tau_1,\tau_0)$,
the upper bound is strictly below one.
\end{proof}

Identical normalized responses give proportional errors even when
\eqref{eq:pairwise-profile-calibration} is far from one.
When $S_2=0$, use the unnormalized identity
\eqref{eq:profile-weights}. With variable common lengths, apply the
comparison within each stratum and average error inequalities,
not unweighted ratios.

\paragraph{Relation to interaction orders and schedules.}
Expanding conditional mutual information and averaging yields
\begin{equation}
d_\tau(s)
=\sum_{r=2}^{s+2}(-1)^r\binom{s}{r-2}
\frac{S_r(\tau)}{\binom nr}.
\label{eq:profile-interaction-transform}
\end{equation}
Indeed,
$I(Z_i;Z_j\mid Z_O)
=\sum_{D\subseteq O}(-1)^{|D|}
I_{|D|+2}(Z_i,Z_j,Z_D)$.
The transform is triangular. For positive $S_2$, identical
normalized responses are therefore equivalent to identical
$S_r/S_2$ for every $r\ge2$.
Moreover, $d_{\tau_1}(s)\le d_{\tau_0}(s)$ for every $s$ is
equivalent to error dominance for every prescribed-size
random-order policy. Sufficiency follows from
\eqref{eq:profile-weights}; necessity follows by using $s$
singleton rounds, one two-token round, and singleton rounds
thereafter. This equivalence ranges over all prescribed size
patterns, not only the fixed-$b$ family.

\paragraph{Pair-specific, shared, and synergistic information.}
If $S_r=0$ for all $r\ge3$, then
\eqref{eq:profile-interaction-transform} gives $d(s)=d(0)$ and
$\mathcal E_{\Pi_b}=\mathcal P_b$.
In contrast, let $Z_i=(T,X_i)$ with mutually independent components.
Then $S_r=\binom nr\Ent(T)$ for $r\ge2$,
$d(0)=\Ent(T)$, and $d(s)=0$ for $s\ge1$.
Only the first round incurs a cost for the shared variable, so
\begin{equation}
\begin{aligned}
\mathcal E_{\Pi_b}(\tau\mid n)
&=(\min\{b,n\}-1)\Ent(T),\\
\mathcal P_b(\tau\mid n)
&=\sum_k\binom{|B_k|}{2}\Ent(T).
\end{aligned}
\label{eq:shared-information-error}
\end{equation}
When $b\mid n$, $2\le b\le n$, and $\Ent(T)>0$, the ratio
$\mathcal P_b/\mathcal E_{\Pi_b}$ is $n/2$.
Thus pairwise dependence can substantially overcount shared
information without invalidating comparisons between
representations with the same normalized response.
Conversely, four fair bits constrained to even parity have
independent proper subsets and $S_2=0$, but two rounds of size two
give $\mathcal E_{\Pi_2}=\log2$. This case is outside the
positive-$S_2$ normalization of the comparison proposition.

\section{WPMI Construction and Its Limits}

\subsection{Shared Prediction on Adjacent Counts}
\label{app:fixed-quota-wpmi}
For the ordinary adjacent table in \eqref{eq:adjacent-counts}, let
$\widehat\mu(u,v)=c(u,v)/c_+$ with $c_+>0$.
Consider unrestricted shared joint and separate predictors:
\begin{align*}
\mathcal L_{\mathrm J}(q)
&=-\sum_{u,v}c(u,v)\log q(u,v),\\
\mathcal L_{\mathrm{sep}}(q_{\mathrm L},q_{\mathrm R})
&=-\sum_{u,v}c(u,v)
\log[q_{\mathrm L}(u)q_{\mathrm R}(v)].
\end{align*}
Their empirical fits are $\widehat\mu$, $\widehat\mu_U$, and
$\widehat\mu_V$. Consequently,
\begin{equation}
\mathcal L_{\mathrm{sep}}^*-\mathcal L_{\mathrm J}^*
=c_+I_{\widehat\mu}(U;V)
=\sum_{u,v}\widehat{\mathcal W}(u,v).
\label{eq:shared-prediction-contrast-appendix}
\end{equation}
WPMI is the contribution of one cell to this contrast. Individual
contributions may be negative although their sum is nonnegative.
The factor $c_+$ inside the logarithm in \eqref{eq:selection}
cannot be dropped: its contribution $c(u,v)\log c_+$ varies
across candidate pairs.

\paragraph{Indexed and pooled dependence.}
Let $\Lambda=\E[(N_\tau-1)_+]>0$ and define the population
occurrence law by
\begin{equation}
\E_\mu f(J,U,V)
=\frac1\Lambda\E_X
\sum_{j=1}^{N_\tau-1}
f((N_\tau,j),Z_j,Z_{j+1}).
\label{eq:ordinary-occurrence-law}
\end{equation}
The index $J=(N_\tau,j)$ retains length and position. Then
\[
\Lambda I_\mu(U;V\mid J)
=\sum_n p_\tau^N(n)\sum_{j=1}^{n-1}
I_{\tau,n}(Z_j;Z_{j+1}),
\]
whereas a shared predictor without access to $J$ gives the pooled
contrast $\Lambda I_\mu(U;V)$. The difference is
\begin{equation}
I_\mu(U;V\mid J)-I_\mu(U;V)
=I_\mu((U,V);J)-I_\mu(U;J)-I_\mu(V;J),
\label{eq:pooling-difference}
\end{equation}
which may have either sign. Uniform sampling of positions does
not equate indexed and pooled mutual information.
The population cell contribution is
\begin{equation}
\mathcal W(u,v)
=\Lambda\mu(u,v)
\log\frac{\mu(u,v)}{\mu_U(u)\mu_V(v)}.
\label{eq:wpmi}
\end{equation}
For the empirical law of $M$ equally weighted examples,
$\Lambda=c_+/M$ and $\widehat{\mathcal W}=M\mathcal W$.

\paragraph{Fixed-canvas interpretation.}
Multiplying an entire count table by a constant $\rho>0$ preserves
its fitted probabilities and multiplies every WPMI score by
$\rho$. At common length $n\ge2$ and $b\ge2$, the pair exposure
$\rho_2(n,b)$ is such a common factor and does not affect ranking.
With variable document lengths, it is not common across occurrences.
The construction uses ordinary document-adjacent counts. Fixed LM
context lengths do not make construction documents length-matched,
and packing may change which boundaries are included.

{

\subsection{One-Step Effect of a Merge on Pooled Mutual Information}
\label{app:one-step-pooled-mi}

WPMI measures a pair type's contribution to the current pooled
joint-versus-separate prediction gap. An actual merge also changes
neighbouring pair types and the number of adjacent positions.
We characterize these effects without assuming a source model
and derive a sufficient condition for decreasing normalized pooled MI.

\paragraph{Setting.}
Fix the current segmented corpus $\{z^{(m)}\}_{m=1}^{M}$
and a distinct-token pair $u_\star\ne v_\star$.
We replace all occurrences of $(u_\star,v_\star)$
within each document by a fresh token $\omega$,
without changing other boundaries.
Since distinct-pair occurrences cannot overlap,
the number of replacements is
$r_\star:=c(u_\star,v_\star)$.
Assume $0<r_\star<c_+$, and let
$c_+'=c_+-r_\star$ denote the post-merge adjacent-pair count. Let $\widehat\mu$ and $\widehat\mu'$ be the empirical adjacent-pair distributions before and after merging, respectively, and write $I:=I_{\widehat\mu}(U;V)$ and $I':=I_{\widehat\mu'}(U';V')$. Define $p_\star:=r_\star/c_+$, $p_{\mathrm L}:=\widehat\mu_{\mathrm L}(u_\star)$, and $p_{\mathrm R}:=\widehat\mu_{\mathrm R}(v_\star)$. The selected pair has
$\mathrm{pmi}_\star:=\log[p_\star/(p_{\mathrm L}p_{\mathrm R})]$
and WPMI score
$\widehat{\mathcal W}(u_\star,v_\star)
=r_\star\mathrm{pmi}_\star$
as in~\eqref{eq:selection}. Finally, let
$E:=\ind\{(U,V)=(u_\star,v_\star)\}$
indicate a removed boundary.
Define $\widehat\mu^-:=\widehat\mu(\cdot\mid E=0)$ and $I^-:=I_{\widehat\mu^-}(U;V)$, the pooled MI computed over adjacent pairs excluding the selected pair.

\begin{proposition}[One-step decomposition and WPMI approximation]
\label{prop:pooled-one-step}
Define $D_\star:=c_+I-c_+'I^-$ and
$\Gamma_\star:=c_+'(I'-I^-)$.
For every finite corpus under the stated substitution,
$\Gamma_\star\ge0$ and
\begin{equation}
c_+I-c_+'I'=D_\star-\Gamma_\star.
\label{eq:pooled-one-step-identity}
\end{equation}
Let $h_2(t):=-t\log t-(1-t)\log(1-t)$,
with the usual endpoint conventions. Then
\begin{equation}
\begin{aligned}
D_\star=c_+\big[
&h_2(p_\star)
-p_{\mathrm L}h_2(p_\star/p_{\mathrm L})-p_{\mathrm R}h_2(p_\star/p_{\mathrm R})
\big],
\end{aligned}
\label{eq:pooled-direct-counts}
\end{equation}
and
\begin{equation}
\left|D_\star-\widehat{\mathcal W}(u_\star,v_\star)\right|
\le c_+'\log\frac{c_+}{c_+'}<r_\star.
\label{eq:pooled-wpmi-remainder}
\end{equation}
Thus $D_\star$ is determined by the original adjacent
count table, and WPMI approximates it within one nat
per replaced occurrence.
\end{proposition}

\begin{proof}
\emph{Surviving boundaries.}
Deleting the $r_\star$ internal boundaries gives a
one-to-one correspondence between surviving original
and post-merge boundaries.
For a post-merge pair $(U',V')$, the original
endpoints are recovered coordinate-wise by mapping
$\omega$ to $v_\star$ on the left and to $u_\star$
on the right, leaving other tokens unchanged.
By data processing, $I^-\le I'$, so
$\Gamma_\star\ge0$. The identity
\eqref{eq:pooled-one-step-identity}
then follows directly from the definitions.

\emph{The direct term.}
Since $(U,V)$ is fixed on $E=1$,
$I_{\widehat\mu}(U;V\mid E)=(1-p_\star)I^-$.
The mutual-information chain rule and
$\Ent(E\mid U,V)=0$ give
\[
\frac{D_\star}{c_+}
=\Ent(E)-\Ent(E\mid U)-\Ent(E\mid V).
\]
Here $\Ent(E)=h_2(p_\star)$,
$\Ent(E\mid U)=p_{\mathrm L}h_2(p_\star/p_{\mathrm L})$,
and $\Ent(E\mid V)=p_{\mathrm R}h_2(p_\star/p_{\mathrm R})$,
proving \eqref{eq:pooled-direct-counts}.

\emph{Comparison with WPMI.}
The selected cell contributes
$p_\star\mathrm{pmi}_\star$ to $I$, while
$\widehat\mu=(1-p_\star)\widehat\mu^-$
on all other cells. Expanding the mutual information,
\begin{equation}
\begin{aligned}
&D_\star-\widehat{\mathcal W}(u_\star,v_\star)=c_+'\Big[
\KL(\widehat\mu^-_{\mathrm L}\|
\widehat\mu_{\mathrm L})
+\KL(\widehat\mu^-_{\mathrm R}\|
\widehat\mu_{\mathrm R})
+\log(1-p_\star)\Big].
\end{aligned}
\label{eq:pooled-remainder-exact}
\end{equation}
Since
$\widehat\mu^-_{\mathrm L}(x)
\le\widehat\mu_{\mathrm L}(x)/(1-p_\star)$,
and likewise for the right marginal, both KL terms
lie in $[0,-\log(1-p_\star)]$. Hence
\[
\begin{aligned}
\left|D_\star-\widehat{\mathcal W}(u_\star,v_\star)\right|
&\le c_+'[-\log(1-p_\star)]=c_+'\log\left(1+\frac{r_\star}{c_+'}\right)
<r_\star,
\end{aligned}
\]
using $\log(1+x)<x$ for $x>0$.
\end{proof}

\begin{corollary}[A sufficient condition for pooled MI to decrease]
\label{cor:pooled-mi-decrease}
Under the preceding setting,
\begin{equation}
\begin{aligned}
I-I'
&=\frac{D_\star-\Gamma_\star-r_\star I}{c_+'}>
\frac{
r_\star(\mathrm{pmi}_\star-I-1)-\Gamma_\star
}{c_+'}.
\end{aligned}
\label{eq:pooled-mi-decrease}
\end{equation}
In particular,
\begin{equation}
\mathrm{pmi}_\star
\ge I+1+\frac{\Gamma_\star}{r_\star}
\quad\Longrightarrow\quad I'<I.
\label{eq:pooled-mi-sufficient}
\end{equation}
If $\Gamma_\star=0$, it suffices that
$\mathrm{pmi}_\star\ge I+1$.
\end{corollary}

\begin{proof}
Since $c_+'=c_+-r_\star$, rearranging
\eqref{eq:pooled-one-step-identity}
gives the equality in~\eqref{eq:pooled-mi-decrease}.
The strict bound
\[
D_\star>
\widehat{\mathcal W}(u_\star,v_\star)-r_\star
=r_\star(\mathrm{pmi}_\star-1)
\]
gives the inequality and the sufficient condition.
\end{proof}

\paragraph{Interpretation and conditional guarantee.}
The one-step decomposition explains when WPMI's local score
translates into a decrease in normalized pooled MI.
The direct term $D_\star$ captures the effect of removing
the selected pair, while $\Gamma_\star\ge0$ accounts for
additional contextual dependence and $r_\star I$ reflects
the reduced number of adjacent positions.
By Corollary~\ref{cor:pooled-mi-decrease},
$\mathrm{pmi}_\star\ge I+1+\frac{\Gamma_\star}{r_\star}\Longrightarrow\quad I'<I$.

The constant one follows from the universal remainder bound,
rather than an assumed margin. For a two-sided stationary first-order
Markov token stream without document-boundary effects, the population
correction $\Gamma_\star$ vanishes under complete substitution
of a distinct-token pair. At a surviving boundary, conditional on
its original endpoints, the left and right contexts are independent
and each endpoint update depends only on its own original endpoint
and its corresponding outer context. The updated endpoints map
deterministically back to the original endpoints, so data processing
in both directions yields $I'=I^-$. In this setting,
$\mathrm{pmi}_\star\ge I+1$ guarantees a decrease. Finite
documents and finite samples need not have a vanishing correction.
Thus, the result provides a conditional one-step guarantee,
not universal monotonicity of WPMI.
It concerns pooled adjacent MI under the stated substitution,
rather than the full indexed $S_2(\tau)$ or parallel
factorization error.

}

\subsection{Construction at a Fixed Vocabulary Budget}
\label{app:optimization}
\begin{algorithm}[H]
\caption{Ordinary-count WPMI construction}
\label{alg:construction}
\begin{algorithmic}[1]
\Require Raw corpus, lossless byte encoder, $B$ additions,
fixed eligibility and tie rules
\State Encode the corpus and initialize an empty ordered merge list
\For{$t=1,\ldots,B$}
  \State Form the full ordinary adjacent table and its row and column sums
  \State Form the feasible positive-count pairs $\mathcal A(\tau)$
  \If{$\mathcal A(\tau)=\varnothing$}
    \State \Return Current encoder marked as incomplete
  \EndIf
  \State Select the maximal score in \eqref{eq:selection}
  using deterministic ties
  \State Add a fresh reversible token and substitute left to right
  without overlaps
  \State Record the rule and update segmentation and counts
\EndFor
\State \Return Encoder and ordered merge list
\end{algorithmic}
\end{algorithm}
All existing vocabulary entries are retained, so $B$ successful
additions give $|V_{\tau_0}|+B$ entries. The recorded rules define
an ordered-replay encoder, while the encoding policy used in the
experiments is specified separately in Appendix~\ref{app:exp-checkpoints}.
The one-step result concerns the construction-time substitutions,
not arbitrary resegmentations using the final vocabulary.
Decoding expands token spellings. Special-token
accounting follows the same vocabulary-budget convention across
methods.

The full adjacent table is formed before candidate filtering.
Eligibility specifies permitted boundaries, maximum spelling length,
and duplicate-spelling rules. A run of $q$ identical tokens has
$q-1$ self-pair edges but only $\lfloor q/2\rfloor$ nonoverlapping
substitutions. Score counts therefore need not equal replacement
counts. The one-step result requires complete substitution of a
distinct-token pair; it does not directly cover partial substitutions
that may arise from occurrence-specific eligibility restrictions.
Negative scores alone do not justify stopping below a fixed
vocabulary budget. A greedy dead end is reported rather than filled
with dummy entries.

\section{Experimental Details}
\label{app:experimental-details}

\subsection{Training details}
\label{app:exp-checkpoints}

\paragraph{Data and preprocessing.}
For LM1B, we use 30,301,028 training and 306,688 test sentences,
applying the MDLM detokenization procedure before tokenizer fitting
and model training. For OWT, we reserve the final 100K documents for
validation and use the preceding 7,913,769 documents for training.
Tokenizers are fitted exclusively on training data.
All methods use a 50K vocabulary including five shared auxiliary
tokens (\texttt{[BOS]}, \texttt{[EOS]}, \texttt{[PAD]},
\texttt{[MASK]}, and \texttt{[UNK]}). This implementation-level
budget includes reserved IDs; the mask state is not a clean token
in the theoretical source vocabulary.
The text frontend uses the GPT-2 ByteLevel pretokenizer and its
reversible 256-byte alphabet, without Unicode normalization or
lowercasing; vocabulary entries do not cross pretokenization
boundaries.

\paragraph{Tokenizer construction and encoding.}
We compare BPE, WordPiece, Unigram, and WPMI. BPE merges the
most frequent adjacent pair. Unigram learns piece probabilities
and prunes its vocabulary according to a unigram likelihood
objective. WordPiece selects the pair maximizing the
normalized association
$c(u,v)/(c(u)c(v))$~\citep{dotan2024effect}. WPMI uses the
count-weighted adjacent-PMI criterion derived in
Section~\ref{sec:method}. Merge-based methods exclude pairs
with fewer than two occurrences, update counts after each
merge, apply nonoverlapping substitutions, and resolve ties
deterministically. At inference, BPE applies its ordered
merge rules, Unigram uses maximum-probability segmentation,
and WordPiece and WPMI share greedy longest-match encoding.
All encoding procedures use deterministic segmentation with
fixed tie-breaking rules. Together with the reversible byte-level
representation and the absence of lossy normalization, this
ensures deterministic, lossless tokenization, preserving
$H(Z^\tau)=H(X)$ as assumed in Section~\ref{sec:tokenization}.

\paragraph{Model and optimization.}
We use a 170M-parameter noncausal diffusion transformer with 12
blocks, hidden width 768, 12 attention heads, FFN width 3072, rotary
position embeddings, GELU activations, dropout 0.1, and untied input
and output embeddings.
All models use the continuous-time absorbing-mask SUBS
parameterization without time conditioning.
LM1B models are trained at sequence length 128 for 1M updates, while
OWT models use length 1024 for 100K updates.
Optimization uses AdamW with learning rate $3\times10^{-4}$,
$(\beta_1,\beta_2)=(0.9,0.999)$, zero weight decay, 2,500 linear
warmup steps, and global gradient clipping at 1.0.
We use a global batch size of 512, bfloat16 mixed precision,
EMA with decay 0.9999, and training seed 1.

\subsection{Metrics}
\label{app:exp-language-details}
\label{app:evaluation-protocol}
For evaluation examples $\{x^{(m)}\}_{m=1}^{M}$, let
$|x^{(m)}|$ denote the raw-byte count.

\paragraph{Bits per byte (BPB).}
BPB measures the estimated sequence-summed denoising loss $\widehat\ell_{\mathrm{MDM}}$ in bits per raw byte:
\begin{equation}
\mathrm{BPB}
=
\frac{\sum_m\widehat\ell_{\mathrm{MDM}}
(x^{(m)};\theta,\tau)}
{(\log 2)\sum_m|x^{(m)}|}.
\label{eq:exp-den-bpb}
\end{equation}

\paragraph{Generative perplexity.}
Let $y^{(s)}$ denote generated samples tokenized for a fixed
reference language model $r$. Generative perplexity is
\begin{equation}
\mathrm{GenPPL}
=
\exp\!\left(
-\frac{\sum_s\sum_{j=1}^{|y^{(s)}|}
\log r(y_j^{(s)}\mid y_{<j}^{(s)})}
{\sum_s|y^{(s)}|}
\right).
\label{eq:exp-genppl}
\end{equation}

\paragraph{Compression and length gap.}
Compression measures raw bytes per token. The length gap measures
the total absolute token-count difference from BPE as a percentage
of BPE's total count. Token counts exclude padding and auxiliary
markers.
\begin{equation}
\operatorname{CR}(\tau)
=
\frac{\sum_m|x^{(m)}|}
{\sum_mN_\tau(x^{(m)})},
\operatorname{Gap}(\tau)
=
100\frac{\sum_m
|N_\tau(x^{(m)})-N_{\mathrm{BPE}}(x^{(m)})|}
{\sum_mN_{\mathrm{BPE}}(x^{(m)})}.
\label{eq:exp-length-metrics}
\end{equation}

\section{Additional Experiments}
\label{sec:additional-experiments}

\subsection{LLM-as-a-Judge Evaluation}
\label{sec:llm-as-a-judge}

To complement Gen.\ PPL and entropy, we further assess
generation quality using an LLM-as-a-judge evaluation
following \citet{wang2026generalized}.
Specifically, we use GPT-5.4 to evaluate unconditional
text samples from our OWT-trained models
(Section~\ref{sec:exp-generation}) across denoising
budgets $K\in\{16,32,64,128,256,512,1024\}$.
Each generated text is evaluated on five dimensions:
clarity, grammaticality, factuality, style, and creativity,
each scored on a 1--10 scale.
We use the same evaluation criteria across the four
tokenizers and report the resulting aggregate judge
scores in Table~\ref{tab:llm-as-judge}.

\begin{table}[t]
\centering

\caption{\textbf{LLM-as-a-judge evaluation on OpenWebText.}
GPT-5.4 evaluates generated text on five quality dimensions
using 1--10 scores. Higher is better; the best result
at each denoising budget is in bold.}
\label{tab:llm-as-judge}

\vspace{2pt}
\footnotesize
\setlength{\tabcolsep}{3pt}
\renewcommand{\arraystretch}{1.05}

\begin{tabular*}{\linewidth}{@{\extracolsep{\fill}}lrrrrrrr@{}}
\toprule
Tokenizer & \multicolumn{7}{c}{Denoising steps $K$} \\
\cmidrule(lr){2-8}
& 16 & 32 & 64 & 128 & 256 & 512 & 1024 \\
\midrule
BPE
& 1.59 & 1.66 & 1.77 & 2.10 & 2.01 & 2.16 & 2.11 \\
WordPiece
& 1.59 & 1.60 & 1.78 & 1.95 & 2.01 & 2.06 & 2.11 \\
Unigram
& 1.60 & 1.60 & 1.86 & 1.91 & 1.91
& \textbf{2.17} & \textbf{2.17} \\
WPMI
& \textbf{1.62} & \textbf{1.76} & \textbf{1.88}
& \textbf{2.14} & \textbf{2.06} & 2.11 & 2.09 \\
\bottomrule
\end{tabular*}
\vspace{-3pt}
\end{table}

WPMI obtains the highest judge score at $K\le256$,
including the aggressive parallel-decoding regime
($K\le128$) where it also achieves the lowest
Gen.\ PPL (Table~\ref{tab:generation-quality}).
At larger budgets ($K=512$ and $1024$),
Unigram scores slightly higher.
These descriptive results are consistent with a benefit of WPMI
under limited denoising budgets, although the advantage does not
extend uniformly to all step counts.

\subsection{Distance-wise Pairwise Mutual Information}
\label{sec:distance-wise-mi}

To examine how well adjacent dependence reflects
longer-range pairwise dependencies, we measure
mutual information across token distances
$d=1,\ldots,31$ for BPE, WordPiece, Unigram,
and WPMI.
We use 100,000 OpenWebText documents with
128-token prefixes and 50,000 LM1B sentences
with 32-token prefixes.

For each tokenizer and distance $d$, we estimate
$I(Z_i;Z_{i+d})$ across examples and average
over eligible position pairs.
To reduce finite-sample estimation bias,
we subtract the mean MI obtained from randomly
shuffled sample correspondences.
We refer to this bias-adjusted statistic as
\emph{MI excess}.

As shown in Figure~\ref{fig:distance-wise-mi},
pairwise dependence is strongest at adjacent
positions and generally decreases with distance
across both datasets.
On OpenWebText, MI excess decreases from
approximately 0.50 at $d=1$ to 0.05 at $d=4$.
A similar decay appears on LM1B, although
Unigram exhibits higher adjacent MI.

These results suggest that adjacent dependence
provides a useful local signal for lexical merging.
However, nonadjacent dependencies remain nonzero,
and their aggregate contributions to $S_2(\tau)$
need not be negligible.
Thus, restricting WPMI to adjacent pairs is a
practical construction choice rather than an
assumption that local MI fully captures global
pairwise dependence.

\subsection{Effect of Packing on Indexed and Pooled MI}
\label{sec:packing-mi}

\begin{table}[t]
    \centering
    \caption{
        \textbf{Effect of packing on indexed and pooled MI.}
        Absolute differences in nats, reported as
        mean $\pm$ standard deviation over 10
        random seeds. Lower is better.
    }
    \label{tab:packing-mi}
    \small
    \setlength{\tabcolsep}{12pt}
    \renewcommand{\arraystretch}{1.1}
    \begin{tabular}{lc}
        \toprule
        Preprocessing &
        Absolute gap (Indexed MI $-$ Pooled MI) $\downarrow$ \\
        \midrule
        Baseline & $0.0329 \pm 0.0001$ \\
        Packed & $\mathbf{0.0273 \pm 0.0001}$ \\
        \bottomrule
    \end{tabular}
\end{table}

The normalized adjacent component of $S_2(\tau)$ averages
position-indexed mutual information, whereas WPMI
uses mutual information computed from pooled
adjacent-pair occurrences.
These quantities coincide when the adjacent-pair
distribution is position-invariant.
We investigate whether sequence packing reduces
the discrepancy between them.

Using the WPMI tokenizer and 100,000 eligible
LM1B test sentences, we compare two preprocessing
settings: \emph{Baseline}, which preserves
sentence alignment, and \emph{Packed}, which
concatenates LM1B sentences into continuous
token sequences.
For more stable MI estimation, we retain the
128 most frequent tokens identified from
separate training data and group all remaining
tokens into an \texttt{OTHER} category.
We compute indexed MI by averaging mutual
information across adjacent positions, and
pooled MI from the aggregated adjacent-pair
distribution.

As shown in Table~\ref{tab:packing-mi},
packing reduced the discrepancy by 17\%
(from 0.0329 to 0.0273 nats),
suggesting that concatenating sequences can
reduce position-dependent effects and bring
pooled MI closer to indexed MI.
Nevertheless, this result does not establish
that the two measures are universally equivalent.

\subsection{Direct Evaluation of Factorization Error}
\label{sec:direct-factorization}

To directly assess tokenizer-dependent factorization error,
we evaluate the oracle sampling cost in
\eqref{eq:conditional_factorization_error} without learned-model
predictions. We consider (i) empirical finite distributions
constructed from OpenWebText and (ii) a synthetic Markov source
with a known probability distribution. Both experiments use
two-token parallel decoding ($b=2$).

\paragraph{Empirical factorization error on OpenWebText.}
We select 100,000 common raw text spans that are encoded into
exactly four tokens by BPE, WordPiece, Unigram, and WPMI.
This ensures identical raw inputs and per-example encoded
lengths across tokenizers. For each tokenizer, we construct
the empirical joint distribution $\widehat p_{\tau,4}$
of the resulting four-token sequences.
Under two-round parallel decoding, the first round selects
two positions and the second round reveals the remaining two.
We compute factorization error by averaging over all six
possible first-round position pairs.
\paragraph{Factorization error on a synthetic source.}
We additionally evaluate a binary Markov source with
self-transition probability $0.8$ at raw sequence lengths
$L\in\{8,12\}$. Since the source distribution is known,
we evaluate the oracle factorization error under
$\Pi_2$ using the tokenizer-induced token distributions,
without learned-model prediction or finite-sample
estimation errors.

\begin{table}[t]
\centering
\caption{\textbf{Direct factorization-error evaluation.}
Oracle factorization error (nats; lower is better) on
empirical OpenWebText distributions and a synthetic
binary Markov source.}
\label{tab:direct-factorization}
\small
\setlength{\tabcolsep}{4pt}
\begin{tabular}{@{}lrrrr@{}}
\toprule
Source & BPE & WordPiece & Unigram & WPMI \\
\midrule
OWT (4 tokens)
& 3.717 & 3.709 & 3.684 & \textbf{3.617} \\
\midrule
Synthetic ($L=8$)
& 0.369 & 0.273 & 0.297 & \textbf{0.253} \\
Synthetic ($L=12$)
& 0.406 & 0.312 & 0.469 & \textbf{0.308} \\
\bottomrule
\end{tabular}
\end{table}

As shown in Table~\ref{tab:direct-factorization},
WPMI achieves the lowest factorization error in both
settings. The empirical experiment controls for raw
inputs and encoded lengths, while the synthetic experiment
isolates factorization error under a known source law.
These results provide direct evidence that tokenization
affects parallel factorization error independently of
learned-model prediction quality. The empirical estimates
remain specific to the constructed finite distributions,
and the results do not imply a universal advantage across
source distributions or sampling schedules.

\end{document}